\documentclass[10pt,twocolumn,letterpaper]{article}

\usepackage[pagenumbers]{cvpr} %

\usepackage{algorithm}
\usepackage{algpseudocode}
\usepackage{amsthm}

\usepackage{bm}
\usepackage{pifont} %
\providecommand{\x}{\mathbf{x}}

\providecommand{\M}{\mathcal{M}}
\providecommand{\N}{\mathcal{N}}

\definecolor{cvprblue}{rgb}{0.21,0.49,0.74}
\usepackage{colortbl}
\definecolor{bestred}{RGB}{255,186,192}
\definecolor{secondorange}{RGB}{255,224,190}

\usepackage[pagebackref,breaklinks,colorlinks,allcolors=cvprblue]{hyperref}

\def\confName{CVPR}
\def\confYear{2027}

\title{ScatterFoam: Relightable 3D Shape Reconstruction of Translucent Objects\\
with Subsurface Scattering on Voronoi Tessellations}

\author{\makebox[0pt][c]{Yu Fan$^{1}$, Briac Toussaint$^{2}$, Jean-S\'ebastien Franco$^{3}$, Christian Theobalt$^{2}$, Edmond Boyer$^{3}$, Diego Thomas$^{1}$}\\
$^{1}$Kyushu University, $^{2}$Max Planck Institute for Informatics, $^{3}$INRIA Grenoble Rhone-Alpes-LJK}

\makeatletter
\patchcmd{\@maketitle}{\vskip .375in}{\vskip\dimexpr .375in-14pt\relax}{}{\PackageError{main}{title patch failed}{}}
\makeatother
\begin{document}
\twocolumn[{%
\renewcommand\twocolumn[1][]{#1}%
\maketitle
\begin{center}
\includegraphics[width=\textwidth]{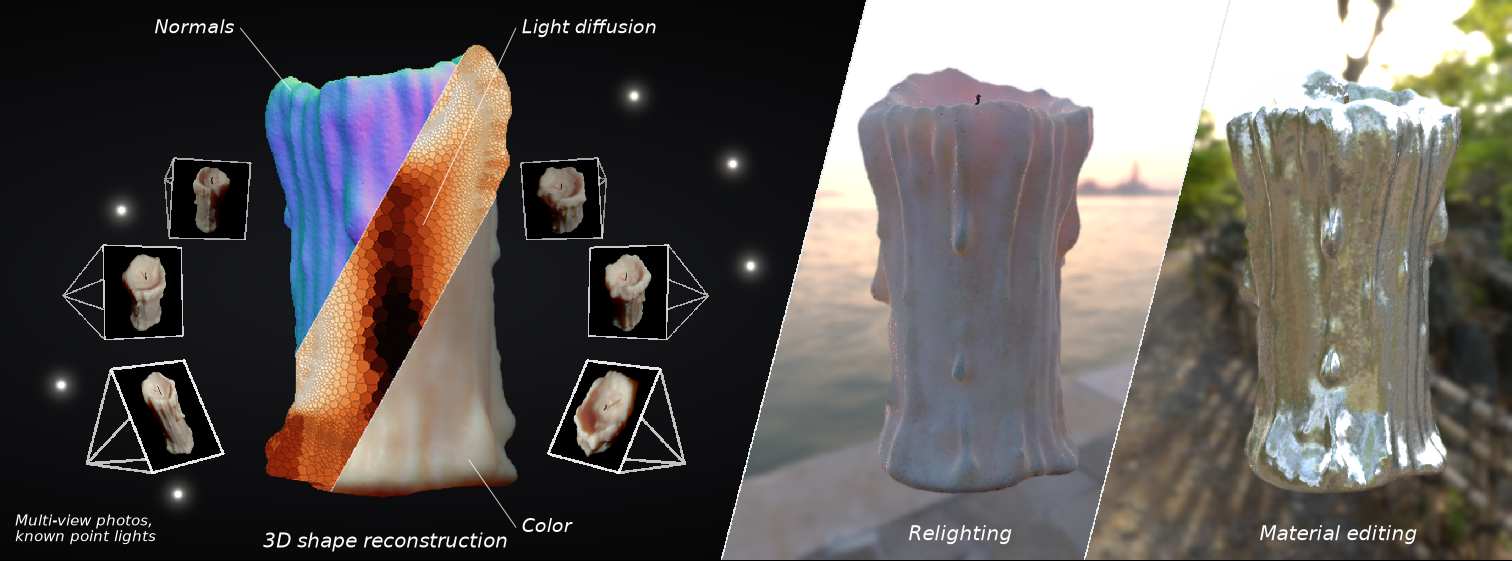}
\captionof{figure}{\textbf{ScatterFoam} reconstructs the 3D shape of translucent
objects from multi-view photographs under known point lights. It models subsurface
scattering inside the object using a Voronoi tessellation: cells carry the surface normals, the light diffusing through the object, and its color (left). The recovered physical properties also enable relighting and editing. Right: relighting under an environment map, and the same object with a metal coat.}
\label{fig:teaser}
\end{center}%
\vspace{1em}
}]

\begin{abstract}

We present ScatterFoam, a physically-based approach for reconstructing and relighting translucent objects from multi-view images under known point lights. Translucent appearance depends on light scattering inside the material, so an opaque reconstruction mistakes the scattered light for shape, while neural rendering methods learn the appearance without modeling light transport or recovering accurate geometry. ScatterFoam represents the object as a signed distance field on an adaptive centroidal Voronoi tessellation, whose cells both define the geometry and discretize light diffusion inside the object. While the surface forms, the scattered light is a diffusion of the irradiance along the surface cells, and the image loss is back-propagated through this diffusion to the SDF; on the recovered shape, the same cells become the finite-volume mesh of the volumetric diffusion equation, through which a physical material is fitted without any network. Geometry, material and illumination are explicitly separated, so the object is relit under unseen point lights and environment maps without retraining. Experiments show that ScatterFoam recovers surfaces several times more accurate than those fused from relightable Gaussian splatting and generalizes better to new lighting.

\end{abstract}

\section{Introduction}
\label{sec:intro}
Reconstructing translucent objects from real images and relighting them under novel illumination is important for realistic digital environments, including virtual reality, digital twins, and simulation. Unlike opaque materials, translucent objects exhibit subsurface scattering, where light enters the surface, propagates through the interior, and exits elsewhere. Since this transport depends on both geometry and material properties, recovering accurate shape and appearance is particularly challenging. Given multi-view images captured with calibrated cameras and known lighting, our goal is to reconstruct a translucent object that can be rendered from arbitrary viewpoints under unseen illumination.

Existing approaches follow two main directions. Physically based inverse rendering explicitly simulates subsurface scattering~\cite{deng2022translucent,nimier2019mitsuba,zhang2021pathspace} and can recover shape and material jointly~\cite{deng2022translucent}, but its Monte Carlo gradients are expensive and noisy. Relightable Gaussian splatting~\cite{bi2024gs3,dihlmann2024sssgs,zheng2026ssdgs} enables efficient rendering by learning light-dependent appearance or approximating scattering, but lacks explicit surfaces and physically based light transport. 
The concurrent VolS-GS~\cite{ahn2026volsgs} adds volumetric diffusion but still relies on neural predictions. The current challenge is one differentiable representation with an explicit surface, whose normals drive reflection, and an interior volume for subsurface scattering, so that geometry and material can be optimized.

Our key idea is to use a unified representation for geometry and subsurface light transport. We represent the object by a signed distance field (SDF) on an adaptive centroidal Voronoi tessellation (CVT), whose cells both define the surface and discretize the interior. Unlike regular voxel grids, Voronoi cells adapt to the reconstructed surface, while their shared faces naturally support finite-volume diffusion, as demonstrated for subsurface scattering by Kang and Kim~\cite{kang2013fvsss}. Building on recent differentiable Voronoi representations~\cite{govindarajan2025radiantfoam,thomas2025vortsdf,toussaint2026cvtsplat}, we use the same adaptive cells for shape reconstruction and volumetric light diffusion. This unified representation allows scattering to inform geometry reconstruction and enables efficient physically based material estimation without a separate volumetric discretization.

Based on this idea, we introduce ScatterFoam, a differentiable, physically based framework for translucent object reconstruction and relighting (\cref{fig:teaser}). Two stages first reconstruct SDF geometry while accounting for subsurface scattering through surface diffusion, then estimate material properties by volumetric diffusion on the fixed geometry, including light that exits and re-enters the object. Separating geometry, material, and illumination without neural networks, ScatterFoam relights under unseen point lights and environment maps without retraining. Experiments show clearly better geometry and robust relighting, with a PSNR drop of only $1.9$ dB under unseen lighting against $4.1$--$8.3$ dB for Gaussian baselines.

Our main contributions are:
\begin{itemize}
    \item \textbf{Scattering-aware shape reconstruction}: we diffuse the irradiance across the surface cells and back-propagate the image loss through this diffusion to the SDF, so that scattered light is not mistaken for shape.
    
    \item \textbf{Material fitting on the same cells}: the Voronoi cells of the reconstruction double as the control volumes of a finite-volume diffusion solver, whose adjoint yields the gradients to fit a physical material without a network.

    \item \textbf{Physically based relighting}, where a new point light or environment map changes only the source term of the same solve, with no retraining.
\end{itemize}

\section{Related Work}
\label{sec:related}

\paragraph{Relightable radiance fields and Gaussians.}
NeRFs and 3D Gaussians~\cite{mildenhall2020nerf,kerbl2023gaussians} have been made relightable by decomposing appearance into BRDF, lighting and visibility~\cite{srinivasan2021nerv,zhang2021nerfactor,gao2024r3dgs,jiang2024gaussianshader} or by learning radiance transfer~\cite{lyu2022nrtf}.
Several methods address the one-light-at-a-time setting we also use. OLAT Gaussians~\cite{kuang2024olat} condition a network on the light. GS$^3$~\cite{bi2024gs3} adds angular Gaussian lobes and a learned residual to a Lambertian term, and RNG~\cite{fan2025rng} learns the appearance without an explicit model. For translucent objects, SSS-GS~\cite{dihlmann2024sssgs} predicts a subsurface term per Gaussian with a network conditioned on light and view, SSD-GS~\cite{zheng2026ssdgs} evaluates a dipole at each Gaussian, and VolS-GS~\cite{ahn2026volsgs} solves diffusion on a voxel grid around the Gaussians with network-predicted coefficients.
In SSS-GS, GS$^3$ and SSD-GS the shadows are also refined by a network, so shadows, highlights and scattered light can compensate for one another~\cite{ahn2026volsgs}.
In all of them the scattered light is computed per Gaussian or on an auxiliary grid, and the Gaussians define no surface.

\vspace*{-0.3cm}

\paragraph{Subsurface scattering.}
Multiple scattering in optically thick media is well described by diffusion~\cite{stam1995diffusion,jensen2001dipole}.
Analytic profiles assume a planar boundary~\cite{donner2005multilayer,deon2011quantized,christensen2015burley}; real-time renderers apply them by blurring the irradiance in screen space or along the surface~\cite{jimenez2009screenspace,jimenez2015separable}, production renderers trace random walks~\cite{chiang2016randomwalk}.
For arbitrary shapes the diffusion equation is solved on grids~\cite{haber2005diffusion}, polygrids~\cite{wang2008polygrid} or finite elements~\cite{arbree2011fem}; 
All of these take the shape as given; we solve on the cells of the reconstruction, which move with the shape, and differentiate the solution.
Differentiable rendering of media~\cite{nimier2019mitsuba,nimier2022trackers,zhang2021pathspace} has reconstructed translucent objects~\cite{deng2022translucent,li2023translucent,deng2024thin,weier2025practical,li2025simultaneous}, but Monte Carlo gradients are slow and noisy and most works assume a known geometry or a dedicated capture. NeuralTO~\cite{cai2024neuralto} and GTSR~\cite{yuan2026gtsr} reconstruct translucent surfaces without relighting them.

\vspace*{-0.3cm}

\paragraph{Voronoi representations.}
Centroidal Voronoi tessellations~\cite{du1999cvt} adapt their cell size to a density with well-shaped cells, and their cells can be computed independently on the GPU from nearest neighbors~\cite{ray2018meshless}. Radiant
Foam~\cite{govindarajan2025radiantfoam} ray traces radiance fields through a differentiable Voronoi diagram,
VortSDF~\cite{thomas2025vortsdf}, CVTSplat~\cite{toussaint2026cvtsplat} and SDFoam~\cite{rech2026sdfoam} reconstruct signed distance fields on Voronoi cells. These methods use the cells for emission and absorption along camera rays. We also use them as the control volumes of a finite-volume solver~\cite{eymard2000fv}.

\section{Preliminaries}
\label{sec:prelim}

\begin{figure*}[t]
  \centering
  \includegraphics[width=\linewidth]{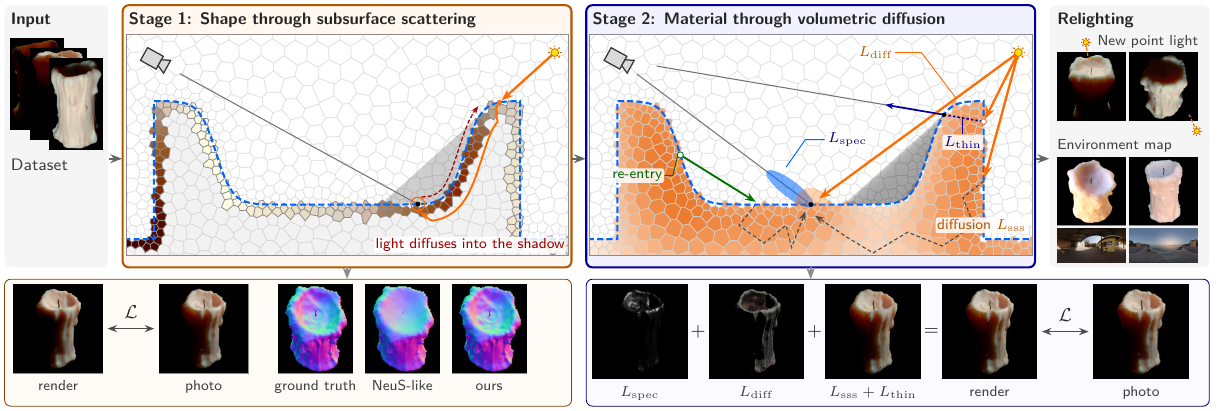}

\vspace{-1mm}
\caption{\textbf{Overview.} Two stages on one Voronoi tessellation, then relighting. \emph{Stage~1} recovers the shape: the direct light of each surface cell is averaged along the neighboring cells, so a lit concavity is bright without being raised, and the image loss travels back through the same cells to the signed distance (dashed). Below: the Stage-1 render against the photograph, and the normals of the ground truth, of a NeuS-like opaque model, which fills the pool, and of ours. \emph{Stage~2} keeps the shape and uses the interior cells as finite volumes. Where a camera ray hits, it collects the light reflected by the surface ($L_{\mathrm{spec}}$, $L_{\mathrm{diff}}$) and the light that entered elsewhere and diffused through the cells ($L_{\mathrm{sss}}$, dashed), including light that left the object and entered it again (re-entry); through a thin wall it also collects the light of the lit far side without scattering ($L_{\mathrm{thin}}$). Below: these terms rendered alone and summed, against the photograph ($L_{\mathrm{spec}}$, $L_{\mathrm{diff}}$ brightened). \emph{Relighting}: a new point light or environment map changes only the light entering the cells.}

  \label{fig:pipeline}
\end{figure*}

\paragraph{Voronoi scene representation.}
The object is a set of Voronoi cells~\cite{govindarajan2025radiantfoam,thomas2025vortsdf} regularized toward a centroidal Voronoi tessellation~\cite{du1999cvt,toussaint2026cvtsplat}. Cell $\Omega_i$ with site $\mathbf{x}_i$ stores a signed distance $f_i$, positive outside; the SDF is linear inside each cell~\cite{toussaint2026cvtsplat} and its zero level set is the surface. Images are rendered as in NeuS~\cite{wang2021neus}: a camera ray crosses the cells front to back and accumulates
\[
C=\sum_k T_k a_k L_k,
\qquad
T_k=\prod_{j<k}(1-a_j),
\]
where $a_k$ is the opacity of segment $k$, a function of the SDF, $T_k$ the transmittance in front of it and $L_k$ its radiance. The image loss is therefore differentiable with respect to the $f_i$. During optimization the cells shrink near the surface and grow in the interior, and the same cells are the volume mesh on which we later solve the diffusion equation.

\vspace{-2.5mm}
\paragraph{Diffusion approximation.}
In optically thick materials such as wax or soap, light scatters many times before it leaves the object and loses its direction, so its transport can be modeled as diffusion~\cite{stam1995diffusion,jensen2001dipole}. The unknown is the \emph{fluence} $\phi(\mathbf{x})$, the radiance integrated over all directions, which obeys
\begin{equation}
\begin{aligned}
-\nabla\cdot(D\nabla\phi)+\sigma_a\phi &= Q
&& \text{in } \Omega,\\
\phi+2D\,\partial_n\phi &= 0
&& \text{on } \partial\Omega.
\end{aligned}
\label{eq:diffusion}
\end{equation}
Light flows from high to low fluence at a rate $D=1/(3\sigma_t)$, is absorbed at rate $\sigma_a$, and enters as the source $Q$; $\sigma_t$ is the extinction coefficient. The boundary condition lets light escape through the surface. The equation is solved per color channel, $\phi$ and $Q$ being scalars~\cite{jensen2001dipole}.

\section{Method}
\label{sec:method}
Given multi-view images captured with calibrated cameras and known point lights, ScatterFoam reconstructs the geometry and material properties of a translucent object in two stages (\cref{fig:pipeline}). Light transport is modeled differently across Voronoi cells: free-space cells do not participate in scattering, surface cells handle reflection and light entering or leaving the object, and interior cells model volumetric scattering and absorption. First, we reconstruct the geometry using an approximate scattering model that diffuses irradiance along the surface cells. Second, with the geometry fixed, we estimate the material properties by solving volumetric diffusion through the interior cells (\cref{eq:diffusion}). Relighting only requires updating the illumination source term.

\subsection{3D Reconstruction with Surface Diffusion}
\label{sec:stage1}

We initialize the SDF from a sphere and progressively adapt the tessellation to the reconstructed surface, following~\cite{toussaint2026cvtsplat}. The geometry is optimized using differentiable
rendering.

To approximate subsurface scattering during geometry optimization, we diffuse incident irradiance across the object surface rather than simulating light transport through its interior. This approach is motivated by diffusion-based scattering models, which approximate subsurface scattering by blurring surface irradiance~\cite{jensen2001dipole,borshukov2003matrix,deon2007skin}. Instead of applying this blur in texture space, we propagate irradiance between neighboring surface cells of the Voronoi tessellation.

\paragraph{Surface cells and irradiance initialization.}
We select a narrow band of Voronoi cells around the zero level set of the SDF, on both sides of the surface. Cells outside it have negligible NeuS opacity (Sec.~3) and do not affect the rendering, so the band is all Stage~1 needs. Its adjacency defines a graph for surface diffusion, which is updated as the geometry evolves. For each cell of the band, we compute the direct irradiance from the known point light, accounting for surface orientation and visibility, and approximate single-bounce indirect illumination $I_i$ from other surface regions. The sum of these contributions initializes the surface diffusion; cells outside the band receive nothing.

\vspace{-2.5mm}
\paragraph{Surface diffusion.}
Light that enters a translucent object leaves it a short distance away. We model this by repeatedly averaging the irradiance of each surface cell with that of its surface neighbors $\N_{\mathcal S}(i)=\N(i)\cap\mathcal S$, starting from the initial irradiance $E_i^{(0)}$ of the previous paragraph:
\begin{equation}
E_i^{(t+1)} = (1-\lambda_c)E_i^{(t)} +\frac{\lambda_c}{|\N_{\mathcal S}(i)|}\sum_{j\in\N_{\mathcal S}(i)}E_j^{(t)},
\label{eq:heat}
\end{equation}
for $K$ steps with a fixed rate $\lambda_c$ per color channel; $K$ and $\lambda_c$ are hyperparameters, set once and shared by all objects. This is a discrete heat diffusion on the surface: after $K$ steps the irradiance is blurred by a kernel of width proportional to $\sqrt{K\lambda_c}$, and it does not cross gaps between separate parts of the object.

\vspace{-2.5mm}
\paragraph{Rendering and optimization.}
Each surface cell emits a blend of direct and diffused irradiance:
\begin{equation}
L_i=\frac{\rho_i}{\pi}\Bigl[(1-\beta_i)\,E_i^{(0)}+\beta_i\,E_i^{(K)}\Bigr],\quad \beta_i=\beta^c(1-\zeta_i),
\label{eq:stage1}
\end{equation}
where $\boldsymbol\rho_i$ is the surface color, $\beta^{c}$ the learned scattered fraction per color channel, and $\zeta_i\in[0,1]$ a learned per-cell suppression factor that removes the diffused term on opaque parts (e.g., a candle wick). A free per-cell $\beta_i$ could explain a shadow by appearance instead of by shape; the global fraction and the bounded factor leave that to the geometry. We composite $L_i$ with the NeuS opacities (\cref{sec:prelim}) and jointly optimize the SDF, $\boldsymbol\rho_i$, $\beta^{c}$, and $\zeta_i$ by minimizing
\begin{equation}
\mathcal{L} = \mathcal{L}_{\mathrm{rgb}}
+\lambda_{\mathrm{s}}\mathcal{L}_{\mathrm{SSIM}}
+\lambda_{\mathrm{m}}\mathcal{L}_{\mathrm{mask}}
+\mathcal{L}_{\mathrm{reg}},
\label{eq:loss}
\end{equation}
with an $L_1$ photometric term, SSIM, the mask term on the accumulated opacity, and regularizers on the SDF (Eikonal and smoothness) and on the rendered depth. Gradients flow through the surface diffusion into the SDF, whose updates are smoothed over the cell graph, so that shadowed concavities are explained by scattering rather than by false geometry. Visibility, $I_i$, and $\mathcal S$ are updated during optimization but not differentiated. Like the profile it approximates, the surface diffusion assumes a locally flat, thick medium. Its width is set by $K$ and $\lambda_c$, not derived from the material. Thickness, re-entry and a per-cell material are left to Stage~2 on the fixed geometry.

\subsection{Material Estimation with Volumetric Diffusion}
\label{sec:stage2}

With Stage~1 geometry fixed (a choice we discuss under limitations in \cref{sec:experiments}), we estimate material parameters by explicitly modeling internal light transport, accounting for path length, absorption, and boundary escape.

\vspace{-2.5mm}
\paragraph{Material representation.}
The interior Voronoi cells, $\mathcal{M}=\{i: f_i<0\}$, represent the translucent medium: each cell is a volume in which light scatters and is absorbed, and the cells adjacent to the surface form the boundary where light enters and exits.

The medium has one mean free path $\ell$ per color channel, the average distance light travels between scattering or absorption events, which sets the extinction coefficient $\sigma_t=1/\ell$. Objects made of several materials need more than one medium, so each cell also carries a multiplier $m_i$ of the extinction per channel, $\sigma_{t,i}=m_i\sigma_t$. Each boundary cell carries a material color $\boldsymbol\rho_i$, converted to a single-scattering albedo $\alpha_i$ following~\cite{chiang2016randomwalk}, the fraction of interactions that scatter rather than absorb; an interior cell takes the color of the nearest boundary cell:
\begin{equation}
\sigma_{a,i}=(1-\alpha_i)\,m_i\sigma_t.
\end{equation}

In addition to these volumetric properties, we optimize surface appearance parameters: the refractive index $\eta$, the roughness $r$ with a per-cell factor $r_i=r\,e^{\delta^r_i}$, and per-cell shading-normal offsets and diffuse shares $w_i$. The refractive index acts only at the surface: it sets the Fresnel reflection of the specular layer and how much of the light leaving the medium passes through that layer toward the camera. Inside, the diffusion boundary is index matched, as in \cref{eq:diffusion}, and light enters without a Fresnel factor. All material parameters are estimated with the geometry fixed, a simplification that prevents appearance variations from being explained by changes in shape.

\vspace{-2.5mm}
\paragraph{Diffusion on Voronoi cells.}
We discretize diffusion (\cref{eq:diffusion}) using a finite-volume method~\cite{eymard2000fv}. Each Voronoi cell acts as a \emph{control volume}: light entering or leaving the cell through its faces is balanced against absorption and incoming illumination.

For an interior cell $i$, this balance is
\begin{equation}
\sum_{j\in\N_{\M}(i)} G_{ij}(\phi_i-\phi_j)
+\bigl(V_i o_i\sigma_{a,i}+G^\partial_i\bigr)\phi_i
=b_i,
\label{eq:fv}
\end{equation}
where $\phi_i$ is the fluence in cell $i$, $V_i$ its volume, $o_i=\operatorname{sigmoid}(-s f_i)$ the NeuS occupancy of its site, with $s$ the sharpness of the NeuS density, learned in Stage~1 and fixed here (one inside the object, one half at the surface), $G^\partial_i=\sum_{j\in\N_{\partial}(i)}G^\partial_{ij}$ sums the escape coefficients of the boundary faces of $i$, and $b_i$ is the light entering the cell: the irradiance at the entry point, attenuated by $e^{-\int\sigma_t}$ along the straight path to the cell.

The exchange coefficient depends on the shared face area $A_{ij}$ and the distance $d_{ij}=\|\x_j-\x_i\|$ between cell sites:
\begin{equation}
G_{ij}=\frac{D}{\sqrt{m_im_j}}\,\frac{A_{ij}}{d_{ij}}\max(o_i,o_j).
\label{eq:coef}
\end{equation}
The boundary coefficient uses the distance from the cell site to the reconstructed surface. Because the face shared by two cells is orthogonal to the segment between their sites, this two-point flux is a consistent approximation~\cite{eymard2000fv}. 

Collecting the equations for all cells gives a sparse linear system, solved independently for each color channel:
\begin{equation}
\bm M(\boldsymbol\theta)\bm\phi=\bm b,
\label{eq:system}
\end{equation}
where $\bm M$ collects diffusion, absorption and escape for the material parameters $\boldsymbol\theta$, and $\bm b$ the incident illumination. $\bm M$ is symmetric positive definite with one nonzero per face, and preconditioned conjugate gradients solve it on the GPU in about 65 iterations for a million cells. It does not depend on the illumination: relighting only updates $\bm b$.

\vspace{-2.5mm}
\paragraph{Differentiable material optimization.}
The fluence determines the subsurface radiance leaving the object, which is rendered and compared with the photographs by the $L_1$ term of \cref{eq:loss}. Because $\bm\phi$ solves a linear system, differentiating the solver's iterations would be costly; instead the gradients reach the material parameters through one additional solve with the same matrix, the adjoint-state method~\cite{plessix2006adjoint,nimierdavid2020radiative}: $\bm M\bm\lambda=\partial\mathcal L/\partial\bm\phi$, and $d\mathcal L/d\theta=\bm\lambda^\top(\partial\bm b/\partial\theta-\partial\bm M/\partial\theta\,\bm\phi)$ plus the direct term. Every entry of $\bm M$ is differentiated, so $\ell$ and $m_i$ are learned through the light exchanged between cells, not only through the source.

We first fit one base color for the whole object and the light-source power, with $\ell$, $r$ and $\eta$ at their start values, then all parameters, global and per cell ($\boldsymbol\rho_i$, $m_i$, $\delta^r_i$, $w_i$, the normal offsets, $\ell$, $r$, $\eta$, power). Light positions are known; the power is one scalar per object, fitted to the training images and shared by all lights, held-out ones included.

\subsection{Rendering and Relighting}
\label{sec:formulation}

\paragraph{Image formation.}
As illustrated in \cref{fig:pipeline}, Stage~2, the outgoing radiance combines four components: specular reflection ($L_{\mathrm{spec}}$), Lambertian reflection ($L_{\mathrm{diff}}$), subsurface-scattered radiance ($L_{\mathrm{sss}}$), and unscattered transmission ($L_{\mathrm{thin}}$). The first two describe surface reflection, while the latter two describe light emerging from the translucent medium. Camera rays composite these contributions using the NeuS opacities:

\begin{equation}
C=\sum_k T_k a_k\big[L_{\mathrm{refl}}(\x_k)+L_{\mathrm{exit}}(\x_k)\big],
\label{eq:pixel}
\end{equation}
\begin{equation*}
L_{\mathrm{refl}}=L_{\mathrm{spec}}+k_d w L_{\mathrm{diff}},\quad
L_{\mathrm{exit}}=k_d(1-w)(L_{\mathrm{sss}}+L_{\mathrm{thin}}),
\label{eq:parts}
\end{equation*}
where $L_{\mathrm{spec}}$ is the specular reflection of a GGX microfacet layer~\cite{walter2007microfacet,heitz2014microfacet}, $L_{\mathrm{diff}}$ is a Lambertian term weighted by the opaque share $w$ of the cell (close to one on the wick of a candle), and $k_d=1-R(\mu_v,r,\eta)$ the share of light that the layer transmits toward the camera, and $R$ being the directional albedo of the GGX layer at the viewing cosine $\mu_v$. $L_{\mathrm{sss}}$ is the light that scattered through the volume and exited at the observed surface point and $L_{\mathrm{thin}}$ is the light that crossed a part thinner than a few mean free paths without scattering, attenuated by $e^{-\sigma_t d}$ over the thickness $d$ along the refracted camera ray. Light that leaves the object and enters it again elsewhere also contributes to $L_{\mathrm{sss}}$. Cells in free space contribute nothing, cells of the surface band carry the specular and the diffuse component, and interior cells diffuse light (\cref{sec:stage2}).

\vspace{-2.5mm}
\paragraph{Subsurface radiance.}
A boundary cell $k$ leaks the flux $\Phi_k$ of the last term of \cref{eq:fv} through its outer faces of projected area $A^\perp_k$. $L_{\mathrm{sss}}$ at an exit point $\x$ is this flux per unit area, averaged over the hit cell and two rings of boundary neighbors with Gaussian weights $\omega_k$ of width twice the cell radius, leaving diffusely:
\begin{equation}
L_{\mathrm{sss}}(\x)=\frac{1}{\pi}\,\frac{\sum_k \omega_k\,\Phi_k}{\sum_k \omega_k\,A^\perp_k}.
\label{eq:readout}
\end{equation}
The exit point is taken about one mean free path along the refracted camera ray, where a random walk would first collide. Light that exits and hits the object again is traced to that point and added to $\bm b$ for a second solve.

\begin{figure*}[t]
  \centering
  \includegraphics[width=\linewidth]{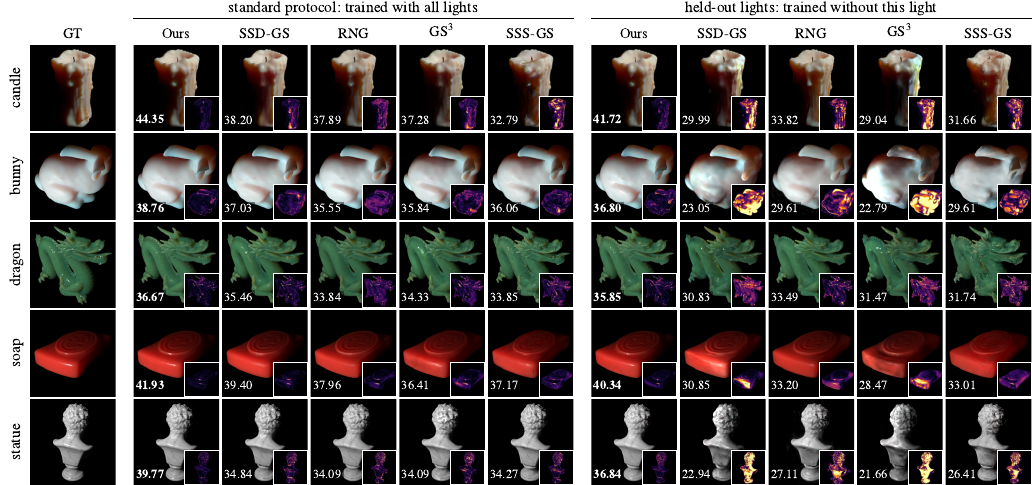}
\caption{\textbf{Novel view and light, synthetic objects.} One test image per object. Left: models trained on all lights. Right: models retrained without the wedge of the light stage that contains this light (Tab.~\ref{tab:main}). Corner: PSNR of the view, best in bold. Inset: $|\mathrm{render}-\mathrm{GT}|$, black 0 to yellow $\geq 0.15$. Under the new light the Gaussian methods lose the light scattered below the surface, see the candle and the statue.}

  \label{fig:qualitative}
\end{figure*}

\vspace{-2.5mm}
\paragraph{Novel illumination.}
A new point light changes only the source $\bm b$ of \cref{eq:system}: its visibility and attenuation are evaluated on the same cells as the camera rays, and the system is solved again with the recovered material. An environment map is approximated by directional lights sampled from it~\cite{debevec2005mediancut}; the diffusion equation is linear in the illumination, so their contributions sum into one source. \Cref{fig:teaser} (right) shows such a render; \cref{sec:experiments} evaluates with point lights.

\providecommand{\method}{ScatterFoam\xspace}
\providecommand{\best}[1]{\cellcolor{bestred}#1}
\providecommand{\second}[1]{\cellcolor{secondorange}#1}
\providecommand{\GSthree}{GS$^3$\xspace}

\section{Experiments}
\label{sec:experiments}

\begin{table*}[t]
\centering\scriptsize
\setlength{\tabcolsep}{2.4pt}
\resizebox{\textwidth}{!}{%
\begin{tabular}{@{}l ccccc ccc c ccccc ccc c@{}}
\toprule
& \multicolumn{8}{c}{standard protocol (test lights close to training lights)} & & \multicolumn{9}{c}{held-out lights (test lights excluded from training)}\\
\cmidrule(lr){2-9}\cmidrule(lr){11-19}
& \multicolumn{5}{c}{PSNR$\uparrow$ per object} & \multicolumn{3}{c}{mean} & & \multicolumn{5}{c}{PSNR$\uparrow$ per object} & \multicolumn{3}{c}{mean} & \\
\cmidrule(lr){2-6}\cmidrule(lr){7-9}\cmidrule(lr){11-15}\cmidrule(lr){16-18}
method & bunny & candle & dragon & soap & statue & PSNR$\uparrow$ & SSIM$\uparrow$ & LPIPS$\downarrow$ & & bunny & candle & dragon & soap & statue & PSNR$\uparrow$ & SSIM$\uparrow$ & LPIPS$\downarrow$ & Drop$\downarrow$\\
\midrule
SSS-GS~\cite{dihlmann2024sssgs} & 35.30 & 34.26 & 35.18 & 36.65 & 35.25 & 35.33 & .9740 & .0286 & & \second{31.34} & 31.82 & 31.70 & 32.97 & \second{29.78} & 31.52 & .9554 & .0480 & \second{4.10}\\
\GSthree~\cite{bi2024gs3} & 34.37 & 38.27 & 36.05 & 38.12 & 35.57 & 36.48 & .9819 & .0231 & & 25.63 & 30.45 & 30.10 & 32.63 & 26.09 & 28.98 & .9479 & .0519 & 7.47\\
RNG~\cite{fan2025rng} & 35.81 & 39.40 & 35.96 & 38.79 & 34.93 & 36.98 & .9854 & .0167 & & 29.31 & \second{34.10} & \second{31.82} & \second{35.34} & 29.30 & \second{31.97} & .9417 & .0523 & 4.89\\
SSD-GS~\cite{zheng2026ssdgs} & \second{37.89} & \second{41.35} & \second{37.44} & \second{40.76} & \second{36.17} & \second{38.72} & \second{.9878} & \second{.0147} & & 27.82 & 31.51 & 31.07 & 35.05 & 26.15 & 30.32 & \second{.9559} & \second{.0428} & 8.27\\
\midrule
\method (ours) & \best{38.30} & \best{44.40} & \best{37.80} & \best{40.82} & \best{40.06} & \best{40.28} & \best{.9893} & \best{.0137} & & \best{37.02} & \best{42.44} & \best{36.26} & \best{39.05} & \best{37.59} & \best{38.47} & \best{.9857} & \best{.0174} & \best{1.89}\\
\bottomrule
\end{tabular}}

\vspace{-1mm}
\caption{\textbf{Novel view and light} on the synthetic objects of SSS-GS~\cite{dihlmann2024sssgs} ($256\times256$, 500 test images per object). Left: the standard protocol, whose test lights lie close to training lights. Right: held-out lights. Every method is retrained without the images lit from an azimuth wedge of $112.5^\circ$ of the light stage (70 of 224 lights, fixed before any result) and tested only on them. Drop: on these same test images, PSNR of the model trained on all lights minus PSNR of the model retrained without the wedge; the two halves use different test images and are not to be subtracted. Best \colorbox{bestred}{red}, second \colorbox{secondorange}{orange}.}
\label{tab:std}\label{tab:relight}\label{sec:novel_lights}\label{tab:main}
\end{table*}

We evaluate on the public release of the synthetic benchmark of SSS-GS~\cite{dihlmann2024sssgs}, also used by SSD-GS~\cite{zheng2026ssdgs}: five translucent objects rendered with Blender Cycles under a light stage of 224 point lights, 500 training and 500 test images per object at $256\times256$, each from its own camera and light. We add three real captures, the physalis from the SSS-GS light stage and the pixiu and cat of NRHints~\cite{zeng2023nrhints}, 66 to 316 test images each, all methods at $512\times512$. In the standard protocol of these datasets the test lights lie close to training lights. To test relighting under new lights we also hold out an azimuth wedge, retrain every method without the images lit from inside it, and test only on those. The baselines are SSS-GS, \GSthree~\cite{bi2024gs3}, SSD-GS~\cite{zheng2026ssdgs} and RNG~\cite{fan2025rng}, retrained with their official code on the same images, and NeuS2~\cite{wang2023neus2} for the geometry. VolS-GS~\cite{ahn2026volsgs}, NeuralTO~\cite{cai2024neuralto} and GTSR~\cite{yuan2026gtsr} had not released their code at the time of submission and are not compared.

\subsection{Synthetic objects}
\label{sec:results}

\begin{figure}[t]
\centering
\includegraphics[width=0.9\columnwidth]{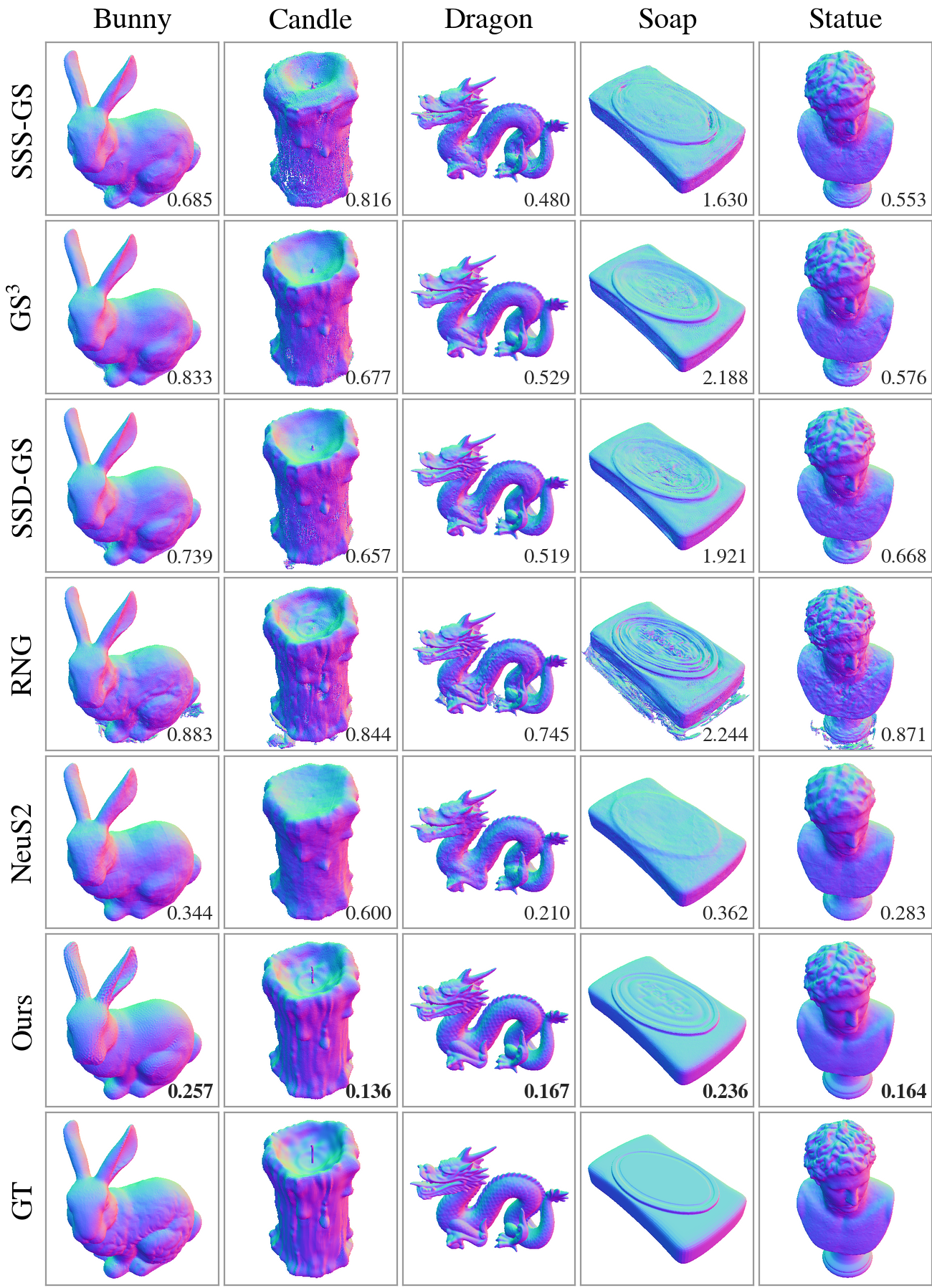}
\caption{\textbf{Reconstructed shapes}: normals, one view per object; corner: Chamfer distance (\%), best in bold. Gaussian baselines: TSDF of their rendered depth (top group of \cref{tab:geometry}); NeuS2 and ours: the model surface (bottom group). The soap logo is a normal map in the ground-truth scene, absent from its mesh.}
\label{fig:geometry}
\end{figure}

\begin{figure*}[t]
  \centering
  \includegraphics[width=\textwidth]{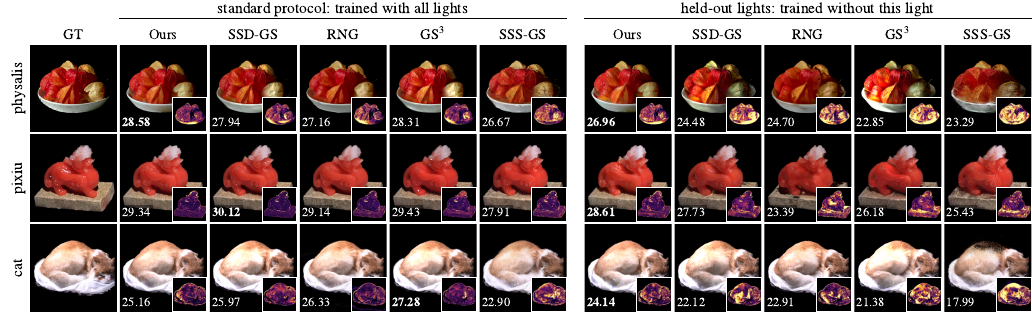}
\caption{\textbf{Real captures} (\cref{tab:real}). One test photograph per object, under the standard protocol (left) and under held-out lights (right). Corner: PSNR of the view, best in bold; inset: $|\mathrm{render}-\mathrm{photo}|$ per pixel, black 0 to yellow $\geq 0.15$. With the light seen in training our error sits on the highlights and along the silhouettes; without it, the insets of the Gaussian methods light up over the whole object.}
  \label{fig:real}
\end{figure*}

\begin{table}[t]
\centering\footnotesize
\setlength{\tabcolsep}{3pt}
\resizebox{\columnwidth}{!}{%
\begin{tabular}{@{}l c ccccc@{}}
\toprule
Method & Mean & Bunny & Candle & Dragon & Soap & Statue\\
\midrule
\multicolumn{7}{@{}l}{\emph{TSDF fusion of the rendered depth}}\\
SSS-GS~\cite{dihlmann2024sssgs} & 0.833 & 0.685 & 0.816 & 0.480 & 1.630 & 0.553\\
\GSthree~\cite{bi2024gs3} & 0.961 & 0.833 & 0.677 & 0.529 & 2.188 & 0.576\\
SSD-GS~\cite{zheng2026ssdgs} & 0.901 & 0.739 & \second{0.657} & 0.519 & 1.921 & 0.668\\
RNG~\cite{fan2025rng} & 1.117 & 0.883 & 0.844 & 0.745 & 2.244 & 0.871\\
NeuS2~\cite{wang2023neus2} & \second{0.715} & \second{0.511} & 0.765 & \best{0.342} & \second{1.552} & \second{0.403}\\
\method{} & \best{0.605} & \best{0.416} & \best{0.477} & \second{0.344} & \best{1.541} & \best{0.246}\\
\textcolor{gray}{Ground-truth mesh} & \textcolor{gray}{0.534} & \textcolor{gray}{0.333} & \textcolor{gray}{0.455} & \textcolor{gray}{0.243} & \textcolor{gray}{1.412} & \textcolor{gray}{0.229}\\
\midrule
\multicolumn{7}{@{}l}{\emph{Surface of the model}}\\
NeuS2~\cite{wang2023neus2} & 0.360 & 0.344 & 0.600 & 0.210 & 0.362 & 0.283\\
\method{} & \best{0.192} & \best{0.257} & \best{0.136} & \best{0.167} & \best{0.236} & \best{0.164}\\
\bottomrule
\end{tabular}}
\caption{\textbf{Chamfer distance} (\% of the ground-truth diagonal; lower is better). Top: every surface obtained by fusing rendered depth into a TSDF, the only surface the Gaussian methods have; gray: the ground-truth mesh through the same fusion. Bottom: the surface of the model itself. Ground truth of bunny and dragon: aligned Stanford scans. Best \colorbox{bestred}{red}, second \colorbox{secondorange}{orange}.}
\label{tab:geometry}
\end{table}

\paragraph{Novel views and lights.}
\Cref{tab:std} summarizes the comparison and \cref{fig:qualitative} shows one test view per object. Under the standard protocol all methods do well, since the test lights lie close to training lights; \method is ahead on every object, most on the candle and the statue, where light travels far below the surface. On the soap SSD-GS is slightly better in SSIM and LPIPS: its painted logo is an opaque layer, which our diffuse share approximates but does not resolve. Under held-out lights the Gaussian methods lose 4 to 8~dB: they learned the scattered light as a function of the light position and now extrapolate. Ours recomputes visibility, irradiance and diffusion for the new light and loses 1.9~dB, so its lead grows to 6.5~dB. Stage~1 alone already generalizes this way (\cref{sec:ablation}); the volumetric stage adds image quality. Stage~1 uses $K=240$ and $\lambda_c=(1,0.15,0.04)$ on every object. Training takes about half an hour per object on one RTX~5080; a new view under a new light renders at 45~FPS at $256\times256$ after a per-object precomputation.

\vspace{-2.5mm}
\paragraph{Geometry.}
\Cref{tab:geometry} and \cref{fig:geometry} compare the surfaces. Ours is the zero level of the signed distance, its unseen bottom closed by a minimal surface. The Gaussian methods define no surface, so we fuse their rendered depth into a TSDF. The fusion itself sets a floor: the ground-truth mesh, rendered and fused the same way, comes back at 0.53\%, our depth within 0.07\% of it, NeuS2's 0.18\% above it. NeuS2, trained on the same images, is the strongest competitor. It assumes a fixed radiance per surface point, which the moving light violates, and explains the light scattered into the pool of the candle with a shallower pool: 3.9\% of the diagonal deep, against 8.7\% for ours and 8.9\% for the ground truth (\cref{fig:geometry}, second column). Our Stage~1 makes the same mistake without the surface diffusion (\cref{sec:ablation}). The soap logo is a normal map in the ground-truth scene, absent from its mesh, which penalizes every method that reconstructs it.

\vspace{-1.0mm}
\subsection{Real captures}
\label{sec:real}
\paragraph{Novel views and lights.}
\Cref{tab:real} gives the three real captures. Under the standard protocol \method leads on the physalis and trails the best Gaussian methods on the pixiu and the cat, by a few tenths of a dB on average. Two things in the photographs lie outside our image model: the light sources are not points, and the texture lines and narrow highlights of the pixiu are finer than our cells, about two pixels at this resolution; a Gaussian with its own learned appearance fits them, a cell with one color does not (\cref{fig:real}, left half). Under held-out lights the ranking turns around: our PSNR drops by about 1~dB, the baselines by 2.6 to 4.4~dB, and \method leads on all three objects.

\begin{table}[t]
\centering\footnotesize
\setlength{\tabcolsep}{2.5pt}
\resizebox{\columnwidth}{!}{%
\begin{tabular}{@{}l cccc cccc c@{}}
\toprule
& \multicolumn{4}{c}{standard protocol} & \multicolumn{5}{c}{held-out lights}\\
\cmidrule(lr){2-5}\cmidrule(l){6-10}
Method & Phys. & Pixiu & Cat & Mean & Phys. & Pixiu & Cat & Mean & Drop$\downarrow$\\
\midrule
SSS-GS~\cite{dihlmann2024sssgs} & 26.35 & 28.45 & 22.18 & 25.66 & 24.35 & 25.82 & 19.16 & 23.11 & \second{2.64}\\
\GSthree~\cite{bi2024gs3} & \second{27.41} & \best{30.41} & \second{26.17} & \best{28.00} & 23.65 & 26.17 & 21.04 & 23.62 & 4.44\\
RNG~\cite{fan2025rng} & 27.15 & 28.86 & \best{26.49} & 27.50 & \second{25.26} & 23.04 & \second{22.15} & 23.48 & 3.99\\
SSD-GS~\cite{zheng2026ssdgs} & 27.40 & \second{30.39} & 25.91 & \second{27.90} & 24.16 & \second{27.29} & 20.38 & \second{23.94} & 4.08\\
\midrule
\method (ours) & \best{28.15} & 29.63 & 25.38 & 27.72 & \best{27.45} & \best{28.43} & \best{24.06} & \best{26.65} & \best{1.13}\\
\bottomrule
\end{tabular}}
\vspace{-1.5mm}
\caption{\textbf{Real captures.} PSNR on the physalis of SSS-GS~\cite{dihlmann2024sssgs} and on the pixiu and cat of NRHints~\cite{zeng2023nrhints}, under the two protocols of \cref{tab:std}; Drop as there. No method sees the test images: SSD-GS and \GSthree\ refine poses and lights on them in their papers, about 1~dB, and we do not. Best \colorbox{bestred}{red}, second \colorbox{secondorange}{orange}.}
\label{tab:real}
\end{table}

\vspace{-1.5mm}
\subsection{Ablation and applications}
\label{sec:ablation}

\paragraph{Ablation.}
\Cref{tab:ablation} removes one component at a time and retrains every later step, on the five synthetic objects. The surface diffusion of Stage~1 matters most for the shape: without it the pool of the candle fills up, the Chamfer distance grows by more than 80\% and the renders lose 2.7~dB. Stopping after Stage~1 costs the most image quality, as its surface model has no thickness or absorption, yet it still beats every baseline under held-out lights. One material for the whole object is the next largest loss. Within the per-cell parameters, the extinction multipliers account for a quarter of the per-cell gain under the standard protocol and a fifth under held-out lights, although that gain itself shrinks from 3.1 to 1.2~dB. Re-entry and the unscattered transmission are small overall but matter at the thin ears of the bunny, where they add 1.1 and 1.7~dB under held-out lights. Blocking the light paths through other parts of the object, instead of attenuating them, would gain a little on this benchmark, whose renderer stops shadow rays at the surface.

\begin{table}[t]
\centering\footnotesize
\setlength{\tabcolsep}{3pt}
\begin{tabular}{@{}l ccc@{}}
\toprule
Variant & Std.\ PSNR$\uparrow$ & Held-out PSNR$\uparrow$ & CD$\downarrow$\\
\midrule
w/o surface diffusion (Stage~1) & 37.61 & 35.84 & 0.352\\
Stage~1 only & 33.80 & 32.66 & \textcolor{gray}{0.192}\\
one material for the object & 37.23 & 37.26 & \textcolor{gray}{0.192}\\
w/o per-cell extinction $m_i$ & 39.54 & \second{38.23} & \textcolor{gray}{0.192}\\
w/o re-entry & \second{40.14} & 38.08 & \textcolor{gray}{0.192}\\
w/o unscattered transmission & 39.80 & 37.88 & \textcolor{gray}{0.192}\\
\midrule
Full model & \best{40.28} & \best{38.47} & \best{0.192}\\
\bottomrule
\end{tabular}
\vspace{-2mm}
\caption{\textbf{Ablation}: one component removed at a time, later steps retrained; means over the five synthetic objects. The geometry is fixed after Stage~1, so the Stage~2 variants share the Chamfer distance of the full model (gray). Held-out PSNR is measured on the wedge images only (\cref{tab:std}), so the two PSNR columns compare rows, not each other. Best \colorbox{bestred}{red}, second \colorbox{secondorange}{orange}.}
\label{tab:ablation}
\end{table}

\begin{figure}[t]
  \centering
  \includegraphics[width=0.85\linewidth]{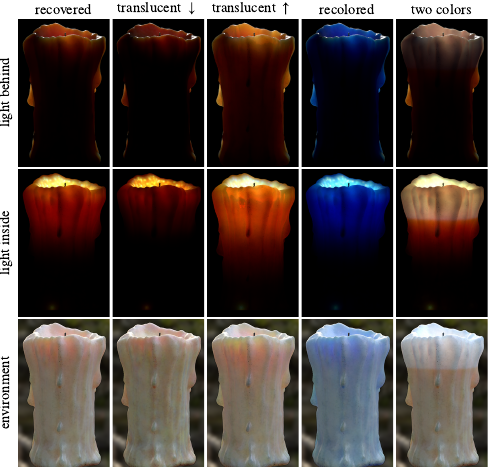}
  \caption{\textbf{Editing the recovered candle.} Mean free path halved ($\downarrow$) and doubled ($\uparrow$), color channels swapped, a white and more translucent wax above mid-height. Top: a point light behind the candle. Middle: the same light inside it. Bottom: an environment map, also seen behind the candle.}
  \label{fig:applications}
\end{figure}

\paragraph{Applications.}
The object has a global mean free path and index of refraction whereas each cell has learnable albedo, extinction and roughness. Changing these values is enough for editing, without retraining. \Cref{fig:applications} makes the wax less and more translucent, changes its color or moves a point light. Renders under an environment map are shown in the last row. Note that the light source can be placed inside of the object, even if this did not happen during training.

\vspace{-2.5mm}
\paragraph{Limitations.}
Geometry is kept constant after Stage~1, because joint volumetric refinement yielded marginal accuracy gains compared to the added cost. In addition, our albedo is defined only on the surface, which only approximates internal opaque parts such as a candle wick. Modeling interior albedo variations is left for future work.

\vspace{-1.5mm}
\section{Conclusion}
\label{sec:conclusion}
We used a Voronoi tessellation both to represent the shape of an object and to estimate light diffusion inside of it. The first training stage diffuses light on the surface for accurate geometric reconstruction. In the second stage, we optimize physical material properties for interior diffusion. Our representation can be relighted without retraining and rendered at interactive rates. The surfaces are substantially more accurate than those of relightable Gaussian splatting, while our relighting has higher photometric accuracy.

\newpage
\section*{LLM Usage Statement}
{\small We used Claude (Anthropic) in two ways. (1) Editing: it polished the language of author-written text, including the related work, experiment descriptions, and statements of claims, and helped refine the layout of author-made figures; it did not contribute ideas, results, or citations. (2) Generation: it generated parts of the implementation code, which the authors reviewed, modified, and tested. The method, experiments, and all reported results are the authors' own. No AI tools were used for data creation, annotation and citations. All citations were verified by the authors.\par}

\section*{Acknowledgment}
{\small\raggedright This work was partly supported by AMED JP26wm0625404 and JSPS/KAKENHI JP26K14883.\par}
{
    \small\setlength{\bibsep}{0pt}
    \bibliographystyle{ieeenat_fullname}
    \bibliography{main}
}

\clearpage
\renewcommand{\theHsection}{S\arabic{section}}
\renewcommand{\theHtable}{S\arabic{table}}
\renewcommand{\theHfigure}{S\arabic{figure}}
\renewcommand{\topfraction}{0.9}\renewcommand{\dbltopfraction}{0.9}\renewcommand{\bottomfraction}{0.6}\renewcommand{\textfraction}{0.07}
\renewcommand{\floatpagefraction}{0.85}\renewcommand{\dblfloatpagefraction}{0.85}\setcounter{topnumber}{3}\setcounter{dbltopnumber}{5}\setcounter{totalnumber}{5}
\makeatletter
\setlength{\@dblfptop}{0pt}\setlength{\@dblfpsep}{18pt plus 2fil}\setlength{\@dblfpbot}{0pt plus 1fil}
\makeatother
\maketitlesupplementary
\renewcommand{\thesection}{S\arabic{section}}
\setcounter{section}{0}
\setcounter{table}{0}\renewcommand{\thetable}{S\arabic{table}}
\setcounter{figure}{0}\renewcommand{\thefigure}{S\arabic{figure}}

\section{Overview}
\label{sec:suppl-overview}
This document gives all metrics of the comparisons in the paper and further results that did not fit in it. \Cref{sec:suppl-tables} reports all metrics on the synthetic objects, the PSNR drop under held-out lights for every object, a second held-out wedge and more test images. \Cref{sec:suppl-real} gives all metrics and more test photographs for the real captures and shows their reconstructed shapes. \Cref{sec:suppl-relight-more} gives relighting under environment maps, the metal coat of Fig.~1 and the rendering speed. \Cref{sec:suppl-protocol} describes the evaluation protocol. The supplementary video shows our renders and those of the baselines under moving lights and cameras.

\section{Synthetic objects}
\label{sec:suppl-tables}
\Cref{tab:suppl-std,tab:suppl-relight} give all metrics per object for the two protocols of \cref{tab:std}. Under the standard protocol, a paired bootstrap over the $500$ test images shows that our margin over the second-best method is significant at the $95\%$ level on four of the five objects.

\paragraph{Drop under held-out lights.}
The Drop column of \cref{tab:std} compares two models of each method on the same test images, those lit from inside the held-out wedge: the model trained on all lights and the model retrained without the wedge. \Cref{tab:suppl-drop} gives this drop per object. Ours loses $1.0$ to $2.5$~dB, the baselines $2.9$ to $9.9$~dB.

\paragraph{A second held-out wedge.}
To check that the held-out results do not depend on the position of the wedge, we also hold out a second wedge. It covers the next $112.5^\circ$ of azimuth with $70$ other light positions, and every method was retrained without the images lit from inside it. Our method is best on every object in both wedges (\cref{tab:suppl-relight,tab:suppl-wedge2}), and its mean PSNR differs by less than $0.1$~dB between the two.

\begin{figure*}[p]
\centering
\includegraphics[width=\linewidth]{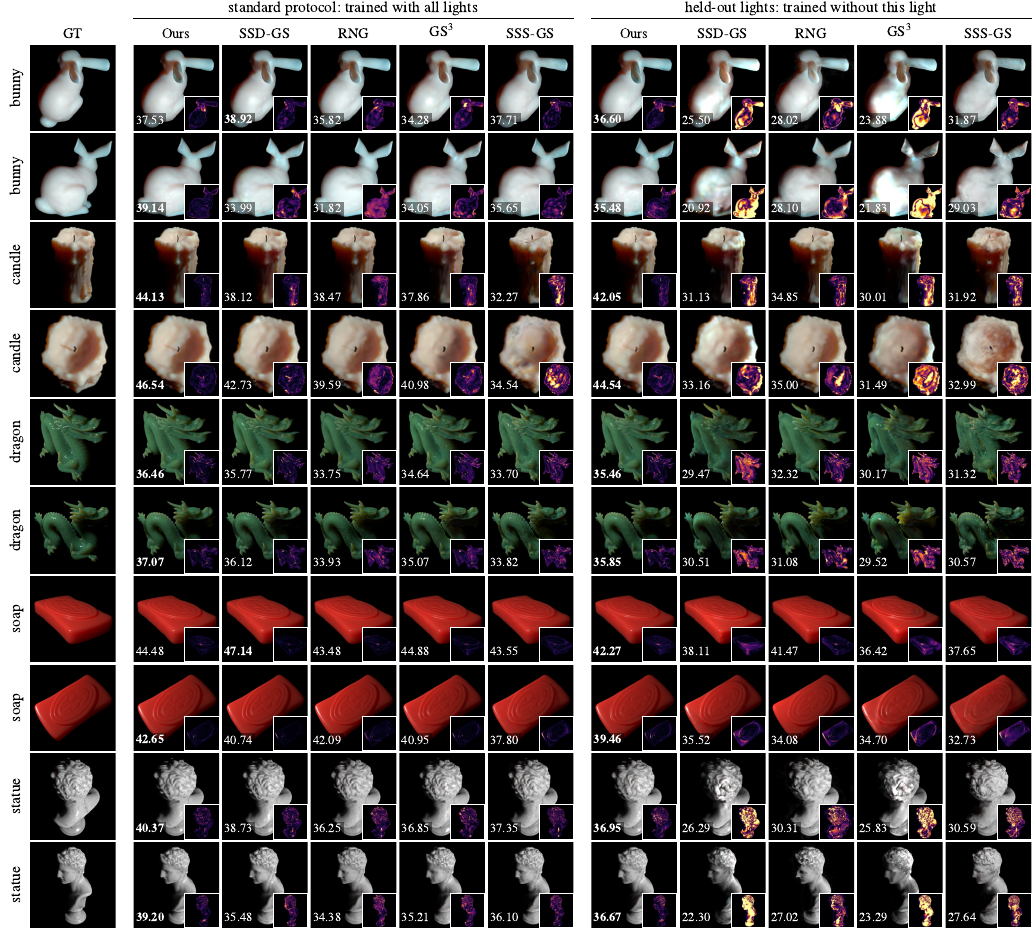}
\caption{\textbf{Synthetic objects, two more test images per object}, laid out as Fig.~3 of the paper. Left: models trained on all lights. Right: models retrained without the held-out wedge, on the same image. Corner: PSNR of the view, best of each half in bold; inset: $|\text{render}-\text{GT}|$ per pixel, black $0$ to yellow $\geq0.15$. The images are chosen by the fixed rule of \cref{sec:suppl-tables}.}
\label{fig:suppl-syn-more}
\end{figure*}

\paragraph{More test images.}
\Cref{fig:suppl-syn-more} adds two test images per object to Fig.~3 of the paper, with the same models, crop and error insets. We choose them by a fixed rule: among the well-lit held-out test images of each object (mean brightness on the object at least the median), we rank the images by our PSNR margin over the best baseline under held-out lights and show the first and the third quartile.

\section{Real captures}
\label{sec:suppl-real}
The physalis was captured in the light stage of SSS-GS. The pixiu and the cat are hand-held captures from NRHints, with a light at a known position in every photograph, which we model as a point light. We use the NRHints release, the same data as SSD-GS. All methods are trained and evaluated at $512\times512$, on $1264$, $562$ and $522$ training photographs. As in SSD-GS, each photograph is multiplied by its matte and placed on black.

\Cref{tab:suppl-real-std,tab:suppl-real-rel} give all metrics for the two protocols of \cref{tab:real}. Under held-out lights our method has the best PSNR on all three objects, and it is ahead of all four baselines in PSNR on $69$ to $87\%$ of the test photographs.

\paragraph{More test photographs.}
\Cref{fig:suppl-real-more} adds two test photographs per object to Fig.~5 of the paper, chosen by the same rule, with the same models, crop and error insets. Under held-out lights we have the best PSNR in five of the six photographs.

\paragraph{Shape.}
The real captures have no reference geometry, so we can only show the surfaces. \Cref{fig:suppl-real-geo} gives their normals in one test view per object, for the models trained on all lights. As in \cref{tab:geometry}, ours is the zero level of the signed distance and the Gaussian methods are the TSDF fusion of their rendered depth. Our surfaces are closed and have no loose fragments. The fused surfaces of SSD-GS and RNG, and to a lesser extent of \GSthree, carry sheets of background around the plate of the physalis, under the pedestal of the pixiu and around the cat. SSS-GS leaves fragments along the lower edges.

\section{Relighting, editing and speed}
\label{sec:suppl-relight-more}
The supplementary video shows renders of every method, with the models trained without the held-out wedge, under point lights that move through the wedge and under rotating environment maps. It also shows the edits of Fig.~6 of the paper and a continuous change of the mean free path.

\paragraph{Environment maps.}
Our point-light model can be relit by an environment map without retraining. We approximate the map by $128$ directional lights (median cut). Each of them enters the medium like a training light, scaled by the learned light power that all lights share, and their sources are summed into one right-hand side, so a map costs as many solves as a single point light. \Cref{tab:suppl-env} compares all methods with Cycles renders of the same scenes, on the three objects whose Blender scenes are available (candle, soap and statue), and \cref{fig:suppl-env} shows one view per object and map. Our method has the best PSNR on all six object--map pairs, $36.24$~dB on average against $33.71$~dB for SSD-GS, the best baseline, and the best mean SSIM. SSD-GS has the best mean LPIPS, $0.0172$ against $0.0173$ for ours.

\paragraph{Metal coat.}
The metal coat in Fig.~1 (right) of the paper is a render-time edit of the recovered candle, without retraining. We make the specular layer of our image model, \cref{eq:pixel} of the paper, a white metal by setting its Fresnel term to one. The layer then passes no light toward the camera, so the subsurface and diffuse terms vanish, and under an environment map the image is the environment reflected by the recovered surface. We lower the roughness to $0.3$ for a sharper reflection. Without subsurface scattering to soften it, the coat shows the recovered shape directly.

\paragraph{Rendering speed.}
\Cref{tab:suppl-fps} gives the frame rate when every frame shows a new view under a new point light. The precomputation takes about $80$~s per object. It solves the light diffusion for $64$ point lights around the object, none of them a test light, and the solution for a new light starts from a combination of these solutions. The lighting part of a frame barely depends on the image size, so the frame time grows slowly with the resolution.

\section{Evaluation protocol}
\label{sec:suppl-protocol}

\paragraph{Baselines.}
SSS-GS, \GSthree, SSD-GS and RNG were trained with their official code and default settings on the $500$ training images of each synthetic object, with the object masks and light positions of the benchmark. All renders, ours included, are evaluated by the same script. No method uses the test views to calibrate exposure, cameras or lights. We changed only how SSS-GS loads the cameras: its official loader ignores the principal point, which is $33$~px (pixiu) and $130$~px (cat) off center on the NRHints captures at $512\times512$, so we pass it to the projection.

\paragraph{Geometry.}
The Gaussian methods have no surface. For the upper part of \cref{tab:geometry}, we render the expected depth of every method, ours included, in the training views at $256\times256$ and fuse it into a TSDF. The ground-truth mesh, rendered and fused the same way, gives $0.53\%$, which is the floor of this protocol. The lower part evaluates our surface and that of NeuS2 directly. The Chamfer distance is computed from area-uniform samples, in percent of the diagonal of the ground-truth bounding box, without aligning, cropping or cleaning the reconstructed surface. For the bunny and the dragon we use the public Stanford scans, aligned to the benchmark scenes.

\paragraph{Held-out lights.}
We split the $224$ light positions of the light stage by azimuth and hold out the $70$ positions inside a wedge of $112.5^\circ$, on all seven rings. The split was fixed before any held-out result was obtained and is the same for all objects. Every method is retrained on the images lit from outside the wedge ($326$ to $343$ per object) and tested on the test images lit from inside it ($146$ to $172$ per object). The real captures use the same rule, with the azimuth measured about the vertical axis of the object. This leaves $91$, $26$ and $29$ test images for the physalis, the pixiu and the cat.

\clearpage
\begin{table*}[p]
{\centering\scriptsize
\setlength{\tabcolsep}{2.1pt}
\resizebox{\textwidth}{!}{%
\begin{tabular}{@{}l ccc ccc ccc ccc ccc ccc@{}}
\toprule
& \multicolumn{3}{c}{bunny} & \multicolumn{3}{c}{candle} & \multicolumn{3}{c}{dragon} & \multicolumn{3}{c}{soap} & \multicolumn{3}{c}{statue} & \multicolumn{3}{c}{mean}\\
\cmidrule(lr){2-4}\cmidrule(lr){5-7}\cmidrule(lr){8-10}\cmidrule(lr){11-13}\cmidrule(lr){14-16}\cmidrule(l){17-19}
method & PSNR$\uparrow$ & SSIM$\uparrow$ & LPIPS$\downarrow$ & PSNR & SSIM & LPIPS & PSNR & SSIM & LPIPS & PSNR & SSIM & LPIPS & PSNR & SSIM & LPIPS & PSNR & SSIM & LPIPS\\
\midrule
SSS-GS & 35.30 & .9771 & .0253 & 34.26 & .9773 & .0271 & 35.18 & .9634 & .0395 & 36.65 & .9768 & .0241 & 35.25 & .9756 & .0268 & 35.33 & .9740 & .0286\\
\GSthree & 34.37 & .9802 & .0257 & 38.27 & .9879 & .0173 & 36.05 & .9756 & .0260 & 38.12 & .9837 & .0260 & 35.57 & .9823 & .0204 & 36.48 & .9819 & .0231\\
RNG & 35.81 & .9868 & \best{.0154} & 39.40 & \second{.9937} & \second{.0080} & 35.96 & .9762 & .0277 & 38.79 & .9875 & \second{.0115} & 34.93 & .9830 & .0209 & 36.98 & .9854 & .0167\\
SSD-GS & \second{37.89} & \second{.9883} & \second{.0156} & \second{41.35} & .9931 & .0087 & \second{37.44} & \second{.9818} & \second{.0209} & \second{40.76} & \best{.9919} & \best{.0091} & \second{36.17} & \second{.9840} & \second{.0194} & \second{38.72} & \second{.9878} & \second{.0147}\\
\midrule
\method{} (ours) & \best{38.30} & \best{.9884} & \best{.0154} & \best{44.40} & \best{.9953} & \best{.0064} & \best{37.80} & \best{.9820} & \best{.0203} & \best{40.82} & \second{.9898} & .0152 & \best{40.06} & \best{.9911} & \best{.0112} & \best{40.28} & \best{.9893} & \best{.0137}\\
\bottomrule
\end{tabular}}
\caption{\textbf{Standard protocol, all metrics} (left half of \cref{tab:std}): $500$ test images per synthetic object at $256\times256$. All objects use the same pipeline and settings. Best \colorbox{bestred}{red}, second \colorbox{secondorange}{orange}; equal values share the color.}
\label{tab:suppl-std}}
\vspace{10pt}
{\centering\scriptsize
\setlength{\tabcolsep}{2.1pt}
\resizebox{\textwidth}{!}{%
\begin{tabular}{@{}l ccc ccc ccc ccc ccc ccc@{}}
\toprule
& \multicolumn{3}{c}{bunny} & \multicolumn{3}{c}{candle} & \multicolumn{3}{c}{dragon} & \multicolumn{3}{c}{soap} & \multicolumn{3}{c}{statue} & \multicolumn{3}{c}{mean}\\
\cmidrule(lr){2-4}\cmidrule(lr){5-7}\cmidrule(lr){8-10}\cmidrule(lr){11-13}\cmidrule(lr){14-16}\cmidrule(l){17-19}
method & PSNR$\uparrow$ & SSIM$\uparrow$ & LPIPS$\downarrow$ & PSNR & SSIM & LPIPS & PSNR & SSIM & LPIPS & PSNR & SSIM & LPIPS & PSNR & SSIM & LPIPS & PSNR & SSIM & LPIPS\\
\midrule
SSS-GS & \second{31.34} & \second{.9616} & \second{.0456} & 31.82 & .9695 & .0357 & 31.70 & .9377 & .0637 & 32.97 & .9617 & .0446 & \second{29.78} & \second{.9466} & \second{.0504} & 31.52 & .9554 & .0480\\
\GSthree & 25.63 & .9377 & .0596 & 30.45 & .9660 & .0400 & 30.10 & .9347 & .0638 & 32.63 & .9699 & .0389 & 26.09 & .9314 & .0570 & 28.98 & .9479 & .0519\\
RNG & 29.31 & .9078 & .0770 & \second{34.10} & \second{.9786} & \second{.0230} & \second{31.82} & .9319 & .0595 & \second{35.34} & .9809 & .0213 & 29.30 & .9094 & .0808 & \second{31.97} & .9417 & .0523\\
SSD-GS & 27.82 & .9508 & .0493 & 31.51 & .9701 & .0326 & 31.07 & \second{.9419} & \second{.0562} & 35.05 & \second{.9832} & \second{.0187} & 26.15 & .9333 & .0570 & 30.32 & \second{.9559} & \second{.0428}\\
\midrule
\method{} (ours) & \best{37.02} & \best{.9850} & \best{.0199} & \best{42.44} & \best{.9928} & \best{.0092} & \best{36.26} & \best{.9770} & \best{.0249} & \best{39.05} & \best{.9887} & \best{.0171} & \best{37.59} & \best{.9851} & \best{.0159} & \best{38.47} & \best{.9857} & \best{.0174}\\
\bottomrule
\end{tabular}}
\caption{\textbf{Held-out lights, all metrics} (right half of \cref{tab:std}): $146$--$172$ test images per object, lit from inside the held-out wedge. Best \colorbox{bestred}{red}, second \colorbox{secondorange}{orange}.}
\label{tab:suppl-relight}}
\vspace{10pt}
{\centering\begin{minipage}{0.46\textwidth}{\centering\footnotesize
\setlength{\tabcolsep}{3.2pt}
{%
\begin{tabular}{@{}l ccccc c@{}}
\toprule
method & bunny & candle & dragon & soap & statue & mean\\
\midrule
SSS-GS & \second{4.14} & \second{2.90} & \second{4.01} & 4.06 & \second{5.38} & \second{4.10}\\
\GSthree & 8.46 & 7.93 & 6.26 & 5.74 & 8.96 & 7.47\\
RNG & 6.18 & 4.66 & 4.39 & \second{3.78} & 5.44 & 4.89\\
SSD-GS & 9.83 & 9.90 & 6.74 & 5.45 & 9.44 & 8.27\\
\midrule
\method{} (ours) & \best{0.99} & \best{1.95} & \best{1.93} & \best{2.07} & \best{2.49} & \best{1.89}\\
\bottomrule
\end{tabular}}
\caption{\textbf{Drop under held-out lights} per object (dB, lower is better), the Drop column of \cref{tab:std}. Best \colorbox{bestred}{red}, second \colorbox{secondorange}{orange}.}
\label{tab:suppl-drop}}
\end{minipage}\par}
\vspace{10pt}
{\centering\footnotesize
\setlength{\tabcolsep}{5pt}
\begin{tabular}{@{}l ccccc ccc c@{}}
\toprule
& \multicolumn{8}{c}{second wedge, $[112.5^\circ,225^\circ)$} & both wedges\\
\cmidrule(lr){2-9}\cmidrule(l){10-10}
method & bunny & candle & dragon & soap & statue & mean PSNR$\uparrow$ & SSIM$\uparrow$ & LPIPS$\downarrow$ & mean PSNR$\uparrow$\\
\midrule
SSS-GS & \second{29.55} & 28.95 & \second{32.04} & 32.62 & \second{31.79} & \second{30.99} & .9527 & .0512 & 31.26\\
\GSthree & 25.34 & 31.03 & 31.21 & 31.44 & 27.31 & 29.27 & .9476 & .0525 & 29.12\\
RNG & 27.61 & \second{34.87} & 30.18 & 32.15 & 29.26 & 30.81 & .9400 & .0586 & \second{31.39}\\
SSD-GS & 26.64 & 32.56 & 31.76 & \second{33.85} & 27.80 & 30.52 & \second{.9545} & \second{.0440} & 30.42\\
\midrule
\method{} (ours) & \best{35.85} & \best{42.93} & \best{36.69} & \best{38.87} & \best{38.29} & \best{38.52} & \best{.9849} & \best{.0184} & \best{38.50}\\
\bottomrule
\end{tabular}
\caption{\textbf{Held-out lights, second wedge} ($70$ other light positions, $139$ to $172$ test images per object). Last column: mean PSNR over both wedges. Best \colorbox{bestred}{red}, second \colorbox{secondorange}{orange}.}
\label{tab:suppl-wedge2}}
\end{table*}

\begin{figure*}[p]
{\centering\footnotesize
\setlength{\tabcolsep}{4pt}
{%
\begin{tabular}{@{}l ccc ccc ccc@{}}
\toprule
& \multicolumn{3}{c}{physalis} & \multicolumn{3}{c}{pixiu} & \multicolumn{3}{c}{cat}\\
\cmidrule(lr){2-4}\cmidrule(lr){5-7}\cmidrule(lr){8-10}
method & PSNR$\uparrow$ & SSIM$\uparrow$ & LPIPS$\downarrow$ & PSNR & SSIM & LPIPS & PSNR & SSIM & LPIPS\\
\midrule
SSS-GS & 26.35 & .9155 & .0691 & 28.45 & .9130 & \best{.0802} & 22.18 & .7743 & .1966\\
\GSthree & \second{27.41} & \second{.9392} & \second{.0616} & \best{30.41} & \second{.9391} & .0823 & \second{26.17} & \best{.8879} & \best{.1429}\\
RNG & 27.15 & .9310 & .0686 & 28.86 & .9188 & .1062 & \best{26.49} & .8150 & .2185\\
SSD-GS & 27.40 & \best{.9398} & .0622 & \second{30.39} & \best{.9408} & \second{.0820} & 25.91 & \second{.8839} & \second{.1490}\\
\midrule
\method{} (ours) & \best{28.15} & .9383 & \best{.0583} & 29.63 & .9237 & .0949 & 25.38 & .8463 & .1775\\
\bottomrule
\end{tabular}}
\captionof{table}{\textbf{Real captures, standard protocol, all metrics} (left half of \cref{tab:real}; 316, 71 and 66 test photographs at $512\times512$). Best \colorbox{bestred}{red}, second \colorbox{secondorange}{orange}.}
\label{tab:suppl-real-std}}
\vspace{6pt}
{\centering\footnotesize
\setlength{\tabcolsep}{4pt}
{%
\begin{tabular}{@{}l ccc ccc ccc@{}}
\toprule
& \multicolumn{3}{c}{physalis} & \multicolumn{3}{c}{pixiu} & \multicolumn{3}{c}{cat}\\
\cmidrule(lr){2-4}\cmidrule(lr){5-7}\cmidrule(lr){8-10}
method & PSNR$\uparrow$ & SSIM$\uparrow$ & LPIPS$\downarrow$ & PSNR & SSIM & LPIPS & PSNR & SSIM & LPIPS\\
\midrule
SSS-GS & 24.35 & .8987 & .0812 & 25.82 & .8921 & \second{.0952} & 19.16 & .7285 & .2341\\
\GSthree & 23.65 & .9107 & .0785 & 26.17 & \second{.9128} & .0953 & 21.04 & \second{.8165} & \best{.1874}\\
RNG & \second{25.26} & \second{.9194} & \second{.0762} & 23.04 & .8799 & .1290 & \second{22.15} & .7881 & .2300\\
SSD-GS & 24.16 & .9133 & .0792 & \second{27.29} & \best{.9181} & \best{.0930} & 20.38 & .8098 & \second{.1921}\\
\midrule
\method{} (ours) & \best{27.45} & \best{.9317} & \best{.0622} & \best{28.43} & .9106 & .1019 & \best{24.06} & \best{.8175} & .1929\\
\bottomrule
\end{tabular}}
\captionof{table}{\textbf{Real captures, held-out lights, all metrics} (right half of \cref{tab:real}; 91, 26 and 29 test photographs lit from inside the held-out wedge). Best \colorbox{bestred}{red}, second \colorbox{secondorange}{orange}.}
\label{tab:suppl-real-rel}}
\vspace{8pt}
\centering
\includegraphics[width=\linewidth]{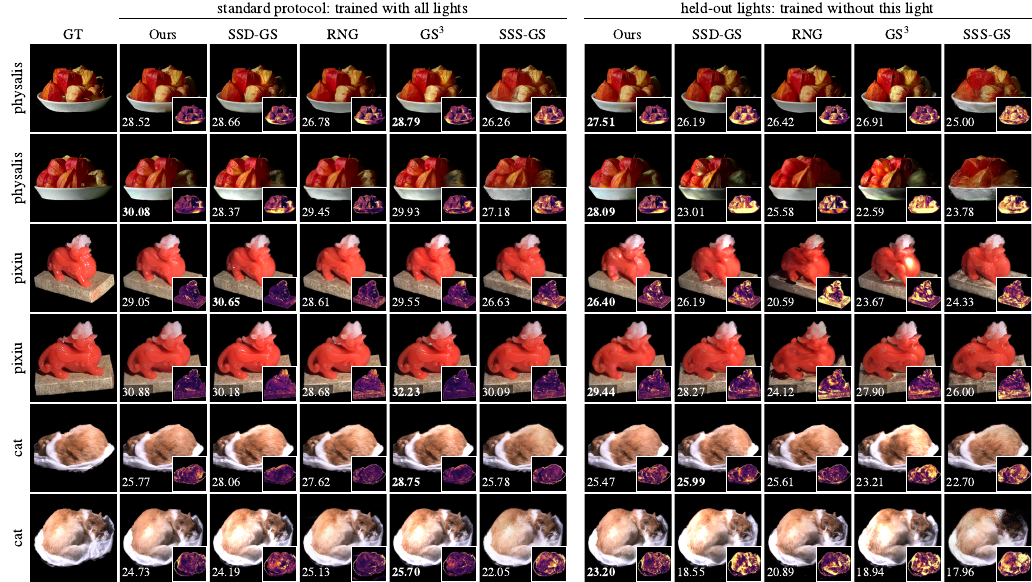}
\caption{\textbf{Real captures, two more test photographs per object}, laid out as Fig.~5 of the paper, with corner and inset as in \cref{fig:suppl-syn-more}. The photographs are chosen by the same rule (Fig.~5 shows the median).}
\label{fig:suppl-real-more}
\end{figure*}

\begin{figure*}[p]
\centering
\includegraphics[width=\linewidth]{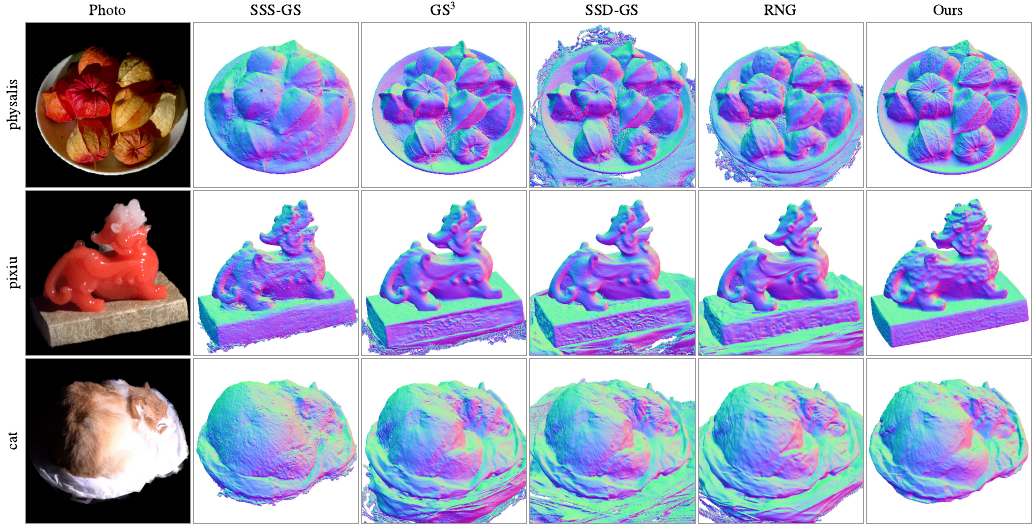}
\caption{\textbf{Reconstructed shapes of the real captures}: normals in one test view per object, models trained on all lights. Ours: zero level of the signed distance. Gaussian methods: TSDF fusion of rendered depth, as in \cref{tab:geometry}. These captures have no reference geometry.}
\label{fig:suppl-real-geo}
\vspace{14pt}
\centering
\begin{minipage}{0.5\textwidth}\centering\footnotesize
\setlength{\tabcolsep}{3.5pt}
{%
\begin{tabular}{@{}l r rrr r@{}}
\toprule
& & \multicolumn{3}{c}{with the precomputation} & \multicolumn{1}{c}{without}\\
object & res. & light (ms) & camera (ms) & FPS & FPS\\
\midrule
candle   & $256^2$ & 14.4 & 6.2 & 48.5 & 21.8 \\
soap     & $256^2$ & 13.6 & 6.1 & 50.8 & 18.0 \\
statue   & $256^2$ & 13.8 & 6.3 & 49.9 & 31.5 \\
bunny    & $256^2$ & 18.0 & 7.8 & 38.7 & 17.8 \\
dragon   & $256^2$ & 20.4 & 6.9 & 36.7 & 20.9 \\
mean     & $256^2$ & --   & --  & 44.9 & 22.0 \\
candle   & $800^2$ & 15.6 & 11.8 & 36.6 & 17.1 \\
\midrule
pixiu    & $512^2$ & 21.7 & 10.1 & 31.5 & 11.4 \\
cat      & $512^2$ & 18.9 & 11.2 & 33.2 & 22.5 \\
physalis & $512^2$ & 18.5 & 9.5  & 35.7 & 24.3 \\
\bottomrule
\end{tabular}
}
\captionof{table}{\textbf{Rendering speed} of the paper models on one RTX~5080, with a new view and a new point light in every frame, averaged over the test views; real captures at their evaluation resolution.}
\label{tab:suppl-fps}
\end{minipage}
\end{figure*}

\begin{figure*}[p]
\centering
\includegraphics[width=\linewidth]{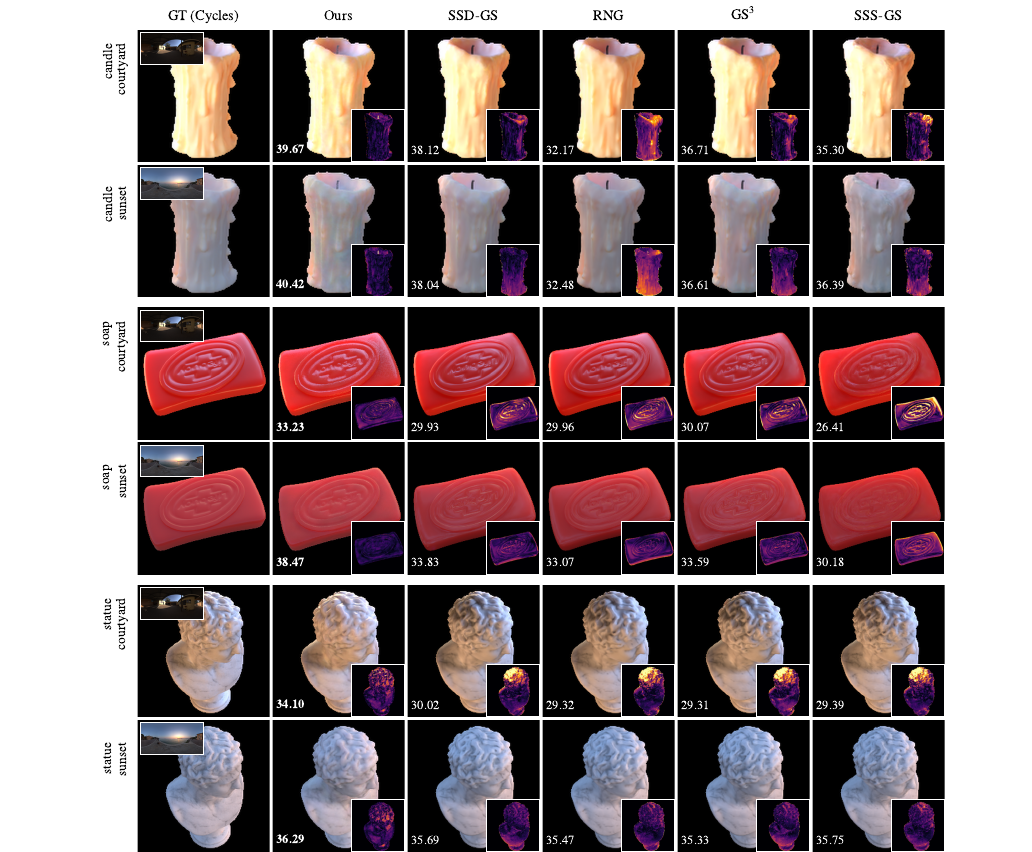}
\caption{\textbf{Relighting under environment maps} (\cref{tab:suppl-env}): one test view per object under both maps, at $256\times256$. Top left of each row: the map. Corner: PSNR of the view, best of the row in bold; inset as in \cref{fig:suppl-syn-more}.}
\label{fig:suppl-env}
\vspace{12pt}
{\centering\footnotesize
\setlength{\tabcolsep}{3pt}
{%
\begin{tabular}{@{}ll ccc ccc ccc ccc ccc@{}}
\toprule
& & \multicolumn{3}{c}{SSS-GS} & \multicolumn{3}{c}{\GSthree} & \multicolumn{3}{c}{RNG} & \multicolumn{3}{c}{SSD-GS} & \multicolumn{3}{c}{\method{} (ours)}\\
\cmidrule(lr){3-5}\cmidrule(lr){6-8}\cmidrule(lr){9-11}\cmidrule(lr){12-14}\cmidrule(lr){15-17}
object & map & PSNR$\uparrow$ & SSIM$\uparrow$ & LPIPS$\downarrow$ & PSNR & SSIM & LPIPS & PSNR & SSIM & LPIPS & PSNR & SSIM & LPIPS & PSNR & SSIM & LPIPS\\
\midrule
candle & courtyard & 33.80 & .9836 & .0161 & 35.65 & .9897 & .0108 & 34.23 & \best{.9929} & \second{.0088} & \second{37.58} & \best{.9929} & \best{.0080} & \best{38.86} & \second{.9901} & .0123\\
candle & sunset & 36.86 & .9879 & .0166 & 37.73 & .9926 & .0099 & 35.03 & \second{.9952} & \second{.0067} & \second{38.93} & \best{.9956} & \best{.0059} & \best{40.30} & .9908 & .0136\\
soap & courtyard & 26.89 & .9353 & .0314 & 28.44 & .9507 & \second{.0245} & 27.72 & .9463 & \second{.0245} & \second{29.09} & \second{.9568} & \best{.0218} & \best{31.70} & \best{.9675} & .0266\\
soap & sunset & 28.35 & .9424 & .0408 & 30.91 & .9447 & .0376 & 30.17 & .9471 & .0337 & \second{31.90} & \second{.9545} & \second{.0325} & \best{36.70} & \best{.9810} & \best{.0175}\\
statue & courtyard & 29.57 & .9773 & \second{.0193} & 29.40 & .9766 & .0212 & 29.31 & .9774 & .0206 & \second{29.78} & \second{.9779} & .0201 & \best{33.94} & \best{.9802} & \best{.0187}\\
statue & sunset & 34.81 & \second{.9877} & \best{.0128} & 34.89 & .9876 & \second{.0147} & 33.97 & .9861 & .0150 & \second{34.98} & \best{.9882} & .0148 & \best{35.91} & .9844 & .0154\\
\midrule
mean &  & 31.71 & .9690 & .0228 & 32.84 & .9737 & .0198 & 31.74 & .9742 & .0182 & \second{33.71} & \second{.9777} & \best{.0172} & \best{36.24} & \best{.9823} & \second{.0173}\\
\bottomrule
\end{tabular}}
\captionof{table}{\textbf{Relighting under environment maps}, against Cycles renders of the same scenes ($8$ to $10$ views per object and map, $256\times256$). All methods use their models of the standard protocol of \cref{tab:std}, without retraining. Best \colorbox{bestred}{red}, second \colorbox{secondorange}{orange}; equal values share the color.}
\label{tab:suppl-env}}
\end{figure*}

\end{document}